# Expert dermoscopic characteristics dataset for presence and spatial localisation

Sarah Hobelsberger[1*]; Cristóbal Lecaros Cornejo[2*]; Franziska Schramm[3*]; Carina Nogueira Garcia[3]; Harald Kittler[4]; Bastian Schilling[5]; Christoph Wies[3,6]; Tim Holland-Letz[7]; Michael Erdmann[8]; Elisa Camela[9]; Frank Friedrich Gellrich[10]; Jan Gunnar Lapins[11]; Sandra Schuh[12]; Gabriela Poch[12]; Cosimo Sarfert[13]; Verena Müller[14]; Konstantin Drexler[15]; Max Schlaak[16]; Valerie Glutsch[17]; Sebastian Wohlfeil[14]; Gerardo Ferrara[18]; Simone Ribero[19]; Tirtha Chanda[3,6]; Maximilian von Knobloch[3]; Arlene Kühn[3]; Titus J. Brinker[3†]

1. Department of Dermatology, Faculty of Medicine and University Hospital Carl Gustav Carus, Technische Universität Dresden, Dresden, Germany.
2. Department of Dermatology, Universidad del Desarrollo, Santiago, Chile.
3. Division of Digital Prevention, Diagnostics and Therapy Guidance, German Cancer Research Center (DKFZ), Heidelberg, Germany.
4. Department of Dermatology, Medical University of Vienna, Vienna, Austria.
5. Department of Dermatology, Venereology and Allergology, Goethe University and University Hospital Frankfurt, Frankfurt am Main, Germany.
6. Medical Faculty, University Heidelberg, Heidelberg, Germany.
7. Department of Biostatistics, German Cancer Research Center (DKFZ), Heidelberg, Germany.
8. Department of Dermatology, Uniklinikum Erlangen, Erlangen, Germany.
9. Department of Clinical Medicine, Ospedale del Mare, Naples, Italy.
10. Department of Dermatology, University Hospital Carl Gustav Carus, Dresden, Germany.
11. Department of Dermatology, Karolinska University Hospital, Stockholm, Sweden.
12. Department of Dermatology and Allergology, University Hospital Augsburg, Augsburg, Germany.
13. Department of Dermatology, Venereology, and Allergology, Charité, Berlin, Germany.
14. Department of Dermatology, Venereology, and Allergology, University Medical Center Mannheim, Mannheim, Germany.
15. Department of Dermatology, University Hospital Regensburg, Regensburg, Germany.
16. Department of Dermatology and Allergology, Vivantes Hospital Spandau, Berlin, Germany.
17. Department of Dermatology, Venereology and Allergology, University Hospital Würzburg, Würzburg, Germany.
18. Department of Anatomic Pathology and Cytopathology, Instituto Nazionale Tumori IRCCS Fondazione “G. Pascale”, Naples, Italy.
19. Department of Medical Sciences, University of Turin, Turin, Italy.

[*] These authors contributed equally.
[†] Correspondence to Prof. Dr. Titus J. Brinker (titus.brinker@dkfz.de)

## Abstract

Expert annotations of dermoscopic characteristics provide clinically interpretable labels for image analysis, yet existing resources vary in observation scope and spatial detail. We present sAIyaSKIN, a dataset of expert annotations linked to 5,000 HAM10000 dermoscopic images. Based on a dermatologist-reviewed ontology, the dataset comprises complementary collections of characteristic-level presence assessments and spatial polygon annotations, capturing both the occurrence and localisation of clinically relevant dermoscopic features. The collections reflect different annotation and validation protocols, enabling investigations across annotators and observation scopes. The release includes ontology definitions, annotation and validation metadata, original polygon coordinates, corrected lesion grouping and reproducible dataset statistics. The resource supports the development and evaluation of clinically interpretable artificial intelligence methods for dermoscopic image analysis, alongside research into expert agreement and the spatial representation of dermoscopic characteristics.

# 1. Introduction

Dermoscopic examination uses named visual characteristics, such as pigment networks, vascular structures, dots and globules, and structureless areas. Expert concept labels support image analysis at this clinically meaningful level rather than through diagnostic categories alone. Reusable annotations should distinguish an assessed characteristic that was absent from a characteristic that was not assessed. For example, an unmarked characteristic offered to an annotator can represent an assessed absence, whereas a characteristic omitted from the interface represents an unobserved label. Where available, polygon annotations additionally identify the image regions in which characteristics were delineated.

Public resources for dermatological concept annotation vary in modality, diagnostic coverage, vocabulary of concepts, and spatial supervision. The $PH^2$ dataset [1] provides lesion segmentation masks, image-level dermoscopic criteria and, where available, colour segmentation masks, while ISIC 2018 [2] additionally provides spatial annotations for five dermoscopic attributes. Derm7pt provides image-level seven-point checklist annotations without corresponding spatial labels [3]. DermXDB [4] and SkinCon [5] provide clinician-defined concept annotations for clinical rather than dermoscopic images, with DermXDB additionally offering spatial annotations for localisable characteristics. Chanda and colleagues released explanatory characteristics and corresponding segmentations restricted to melanoma and naevus images, with the reference diagnosis disclosed to annotators [6]. IMA++ provides multiple whole-lesion segmentation masks for a subset of its dermoscopic images [7].

In contrast, sAIyaSKIN combines a broad dermoscopic vocabulary with presence and polygon annotations across 5,000 images. This increases the depth of expert annotation on an existing image cohort rather than creating new patient photographs. Of its 46 terms, 41 are shared across the collections, and five additional terms were assessed in DC-PRESENCE-ALL. The ontology follows published dermoscopic terminology [8–20] and provides operational definitions for both specific and composite morphological categories. The four protocols were designed to capture complementary presence and localisation information. Their labels should not be treated as interchangeable reference standards.

The seven source diagnostic groups are actinic keratoses and intraepithelial carcinoma/Bowen disease (AKIEC), basal cell carcinoma (BCC), benign keratosis-like lesions (BKL), dermatofibroma (DF), melanoma (MEL), melanocytic naevi (NV) and vascular lesions (VASC). These were inherited from HAM10000. The interface in the two presence collections did not display the recorded diagnosis, whereas the spatial collections offered diagnosis-relevant terms for polygon annotation. This distinction defines which negative and unobserved values can legitimately be compared.

# 2. Methods

**Source images, sampling, and duplicate correction**

From the 10,015 HAM10000 [21], we selected 5,000 images, including at most one image per original HAM10000 lesion identifier, with an image chosen at random if an original lesion identifier occurred more than once. After selection, a published audit of previously missed repeated lesions [22] and additional manual review identified repeated lesions missed by the original identifiers, so the 5,000 images correspond to 4,987 lesion groups.

**Characteristic vocabulary and observation scope**

The dermatologist-reviewed ontology contains 46 named dermoscopic characteristics, including a core of 41 shared across all four collections. The core was assembled from published descriptions of the seven diagnoses [9–20] and aligned with consensus terminology [8]. Dermatology experts reviewed term names, operational definitions and diagnosis-specific availability. The ontology contains stable characteristic identifiers, preferred and descriptive terminology, morphological objects, full definitions, grouping assignments and collection membership. Some terms intentionally combine appearances with similar clinical terminology and should not be interpreted as anatomically independent structures.

Five additional terms are available in DC-PRESENCE-ALL: fibrillar pattern, haemorrhage/haemorrhagic dots, hypopigmentation/depigmentation, brown structureless area and red structureless area.

Observation scope depends on the protocol (Fig. 1). The two spatial collections offered only terms assigned to the image’s recorded source diagnosis. An offered term without a polygon is an assessed absence (`0`). A term that was not offered is unobserved and must remain blank, not be coded as `0`. Both presence collections asked about every available term for every image and recorded explicit present or absent decisions. Their interface did not display the recorded diagnosis, although a dermatologist could still infer a likely diagnosis from the image.

The ontology contains 46 named characteristics, but DC-PRESENCE-ALL stores 45 binary decisions and DC-PRESENCE-BALANCED stores 40 because symmetry/asymmetry was a single mutually exclusive choice. In the spatial protocols, symmetry and asymmetry were independent optional, diagnosis-scoped terms. Therefore, their coding must not be automatically equated with the forced-choice presence field.

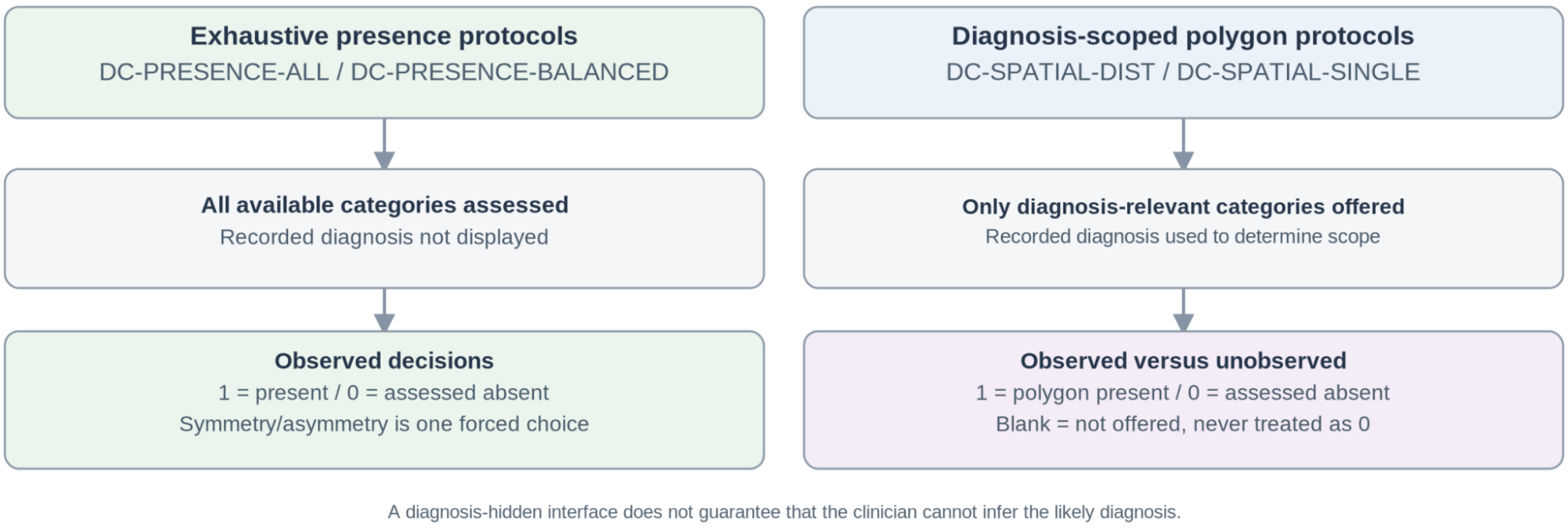

**Figure 1. Observed, absent, and unobserved label semantics in the two protocol types.** Prevalence denominators count only characteristics offered for assessment, not all image records.

## Annotation Interfaces and Workflow States

The spatial collections (DC-SPATIAL-DIST, DC-SPATIAL-SINGLE) used a web interface to draw one or more polygon regions for an offered characteristic (Fig. 2). Polygon coordinates are expressed in the 600 x 450 source-image coordinate system. The presence collections (DC-PRESENCE-ALL, DC-PRESENCE-BALANCED) used an interface for explicit binary decisions without polygon drawing.

The dataset distinguishes final-stage records from available earlier states and record validation sign-off separately. Reviewers could see primary annotations, so their decisions are not independent blinded readings. Completion of validation does not imply a clinically adjudicated ground truth. The published stage, rater role and validated fields allow users to select the intended primary, reviewer or earlier opinion.

Annotations were linked to the source photographs through HAM10000 lesion identifiers. The harmonisation procedure checked image membership, ontology membership, label observation scope, source-image dimensions, polygon instance relationships and workflow metadata. Original polygon vertices were preserved.

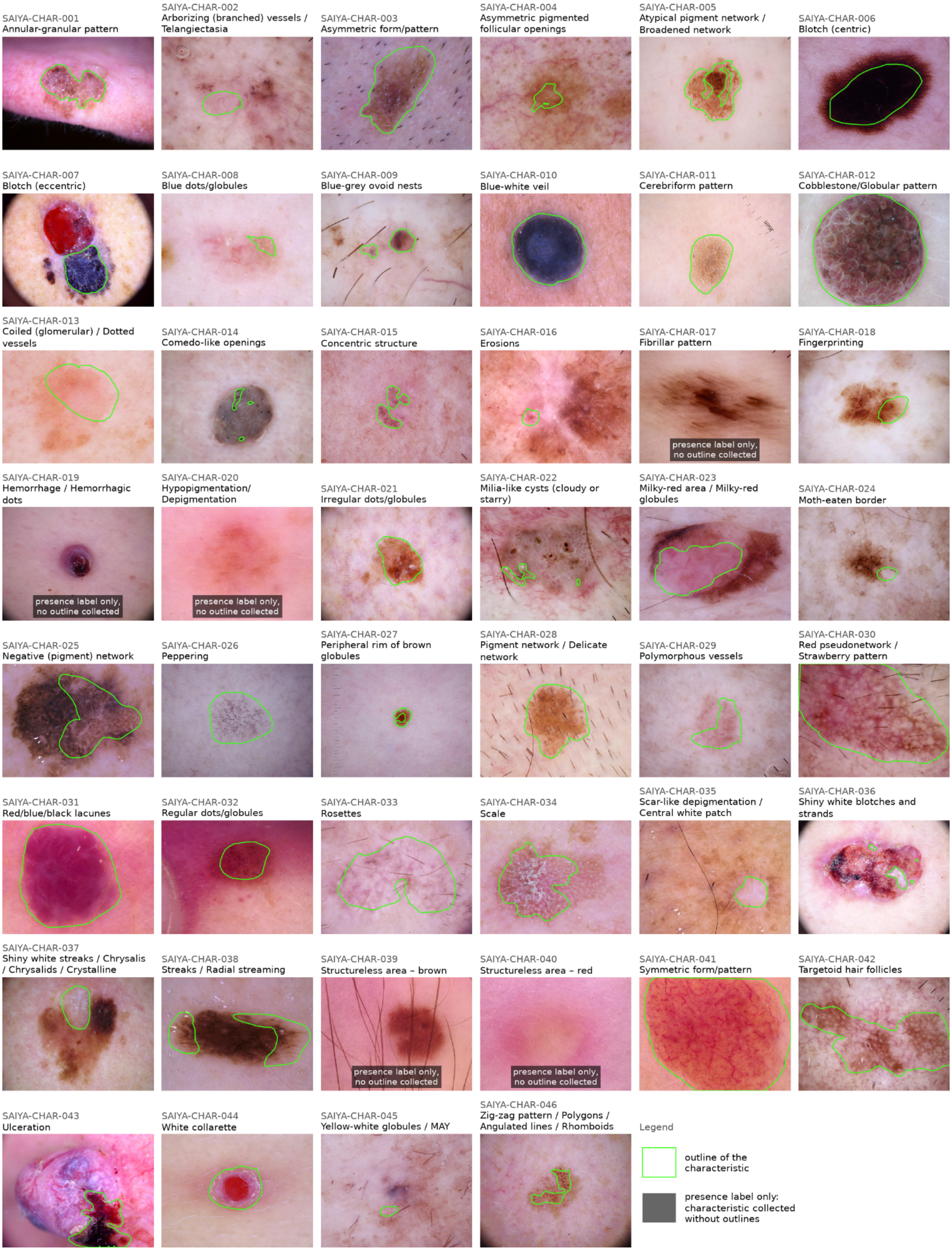

**Figure 2. Examples of the 46 sAIyaSKIN characteristics.** Coloured polygons are drawn on blank source-image coordinate frames to illustrate the geometric data. The underlying dermoscopic images can be joined using the released manifest.

# 3. Results

The 5,000 source images represent 4,987 corrected lesions after elimination of duplicates. The original source diagnosis and diagnostic verification variables were taken from HAM10000. Melanocytic naevi are the largest diagnosis category; dermatofibromas and vascular lesions have small image counts (Table 1).

**Table 1. Image counts by original diagnostic verification method.** Counts in parentheses are corrected lesion groups within sAIyaSKIN; for BKL and NV we denote number of images (number of lesions), whereas AKIEC, BCC, DF, MEL, and VASC contain equal image and lesion group counts.

| Source diagnosis | Histopathology | Consensus | Follow-up | Total |
| --- | --- | --- | --- | --- |
| Actinic keratoses and intraepithelial carcinoma / Bowen’s disease (AKIEC) | 228 | 0 | 0 | 228 |
| Basal cell carcinoma (BCC) | 327 | 0 | 0 | 327 |
| Benign keratosis-like lesions (BKL) | 487 | 206 (200) | 0 | 693 (687) |
| Dermatofibroma (DF) | 29 | 44 | 0 | 73 |
| Melanoma (MEL) | 614 | 0 | 0 | 614 |
| Melanocytic naevi (NV) | 1,367 (1,366) | 332 (326) | 1,268 | 2,967 (2,960) |
| Vascular lesions (VASC) | 33 | 65 | 0 | 98 |
| **Total** | 3,085 (3,084) | 647 (635) | 1,268 | 5,000 (4,987) |

The distribution of dermoscopic characteristics varied considerably across diagnoses and data collections. Table 2 summarises this as the mean prevalence of each characteristic per diagnosis, averaged with equal weight over the data collections in which the characteristic was offered for that diagnosis. Several characteristics were concentrated in single diagnoses, for example red/blue/black lacunes in VASC (88.7%), arborizing vessels in BCC (68.9%) and cerebriform pattern in BKL (25.5%), whereas irregular dots/globules were most frequent in MEL (64.4%) and pigment network in DF (58.2%) and NV (52.0%). Since the collections differ in their observation scopes, annotation protocols and image compositions (DC-PRESENCE-BALANCED contains only 20 images per diagnosis), these means describe the annotations across collections and should not be read as prevalence in the full 5,000-image set.

**Table 2. Annotation prevalence (%) of the dermoscopic characteristics by diagnosis averaged over the four data collections.** Because the collections differ in observation scope, the number of values behind a mean differs between cells: unmarked cells average all four collections, cells marked ** average DC-PRESENCE-ALL and DC-PRESENCE-BALANCED only, and cells marked * (fibrillar pattern, hemorrhage, hypopigmentation and the two structureless-area terms) come from DC-PRESENCE-ALL alone, because these terms were not offered in the other collections.

| Characteristic | AKIEC | BCC | BKL | DF | MEL | NV | VASC |
| --- | --- | --- | --- | --- | --- | --- | --- |
| Annular-granular pattern | 19.4** | 5.6** | 6.1** | 0.0** | 4.6 | 0.1** | 0.0** |
| Arborizing (branched) vessels / Telangiectasia | 21.8** | 68.9 | 10.3** | 9.3** | 8.9** | 2.5** | 2.6** |
| Asymmetric form/pattern | 96.2** | 94.4** | 68.8** | 53.1** | 88.1 | 46.4** | 30.3** |
| Asymmetric pigmented follicular openings | 14.5** | 0.6** | 6.6** | 0.0** | 6.6 | 0.7** | 0.0** |
| Atypical pigment network / Broadened network | 33.1** | 9.3** | 20.1** | 13.0** | 56.8 | 24.6** | 0.5** |
| Blotch (centric) | 0.4** | 0.2** | 1.1** | 0.0** | 3.3** | 12.7 | 1.5** |
| Blotch (eccentric) | 3.8** | 3.1** | 7.2** | 3.2** | 20.6 | 5.2** | 2.5** |
| Blue dots/globules | 4.7** | 46.1 | 1.2** | 0.0** | 1.6** | 0.6** | 1.0** |
| Blue-grey ovoid nests | 0.4** | 49.0 | 0.0** | 0.0** | 0.0** | 0.1** | 0.0** |
| Blue-white veil | 0.4** | 12.4** | 5.9** | 3.2** | 20.6 | 7.9** | 9.9 |
| Cerebriform pattern / Brain-like structure / Fissures and ridges / Gyri and sulci / Fat fingers | 0.7** | 0.8** | 25.5 | 1.4** | 0.3** | 0.4** | 0.0** |
| Cobblestone/Globular pattern | 0.9** | 0.8** | 2.6** | 4.1** | 7.9** | 5.4 | 0.0** |
| Coiled (glomerular) / Dotted vessels | 32.3 | 9.8** | 19.5** | 27.5 | 16.5** | 16.0** | 7.7** |
| Comedo-like openings | 0.2** | 2.5** | 18.6 | 0.0** | 0.2** | 0.3** | 0.0** |
| Concentric structure / Concentric globules / Spoke wheel area / Leaf-like area | 7.3** | 45.8 | 0.6** | 0.0** | 0.6** | 0.4** | 0.0** |
| Erosions | 11.4 | 17.3** | 3.8** | 5.2** | 2.5** | 0.6** | 4.5** |
| Fibrillar pattern | 0.0* | 0.0* | 0.0* | 0.0* | 0.2* | 1.8* | 0.0* |
| Fingerprinting | 6.0** | 3.4** | 10.2 | 0.0** | 7.5** | 0.7** | 0.0** |
| Hemorrhage / Hemorrhagic dots | 11.4* | 17.7* | 8.8* | 6.8* | 3.1* | 0.8* | 10.2* |
| Hypopigmentation/Depigmentation | 32.0* | 13.5* | 28.7* | 46.6* | 27.9* | 20.5* | 2.0* |
| Irregular dots/globules | 49.1** | 46.7** | 26.6** | 13.7** | 64.4 | 24.1** | 0.0** |
| Milia-like cysts (cloudy or starry) | 3.2** | 0.3** | 15.1 | 1.4** | 0.8** | 0.6** | 0.0** |
| Milky-red area / Milky-red globules | 29.8** | 25.5** | 3.5** | 15.0** | 9.3 | 2.2** | 5.8 |
| Moth-eaten border | 16.7** | 2.0** | 23.7 | 6.6** | 10.3** | 0.9** | 0.0** |
| Negative (pigment) network / Inverse network / Reticular depigmentation | 0.7** | 0.0** | 0.9** | 14.8** | 13.0 | 4.9 | 0.0** |
| Peppering | 22.3** | 4.8** | 22.1 | 2.1** | 18.7 | 6.5** | 0.0** |
| Peripheral rim of brown globules | 0.0** | 0.2** | 0.4** | 0.0** | 4.8** | 4.1 | 0.0** |
| Pigment network / Delicate network | 31.5** | 11.3** | 25.2 | 58.2 | 47.3** | 52.0 | 1.0** |

| Characteristic | AKIEC | BCC | BKL | DF | MEL | NV | VASC |
|---|---|---|---|---|---|---|---|
| Polymorphous vessels | 39.6** | 36.1** | 19.9** | 27.2 | 32.9 | 5.6** | 10.0 |
| Red pseudonetwork / Strawberry pattern | 14.8 | 0.5** | 1.1** | 0.0** | 1.4** | 0.1** | 0.0** |
| Red/blue/black lacunes | 1.5** | 3.1** | 1.5** | 0.7** | 2.0** | 0.8** | 88.7 |
| Regular dots/globules | 4.2** | 0.6** | 5.7** | 5.5** | 12.8** | 32.2 | 0.0** |
| Rosettes | 11.2 | 0.6** | 1.1 | 2.5** | 1.3** | 0.5 | 0.5** |
| Scale | 43.8 | 29.5** | 33.2** | 44.9** | 15.1** | 12.4** | 22.3** |
| Scar-like depigmentation / Central white patch | 15.6** | 10.8** | 7.8** | 49.6 | 10.5 | 0.4** | 1.0** |
| Shiny white blotches and strands | 5.8** | 24.3 | 1.5** | 9.6** | 8.7** | 0.4** | 7.7** |
| Shiny white streaks / Chrysalis / Chrysalids / Crystalline | 8.2** | 14.4 | 2.8** | 22.1 | 15.6 | 1.3** | 8.2** |
| Streaks / Radial streaming | 7.4** | 1.5** | 3.7** | 0.7** | 16.8 | 11.5** | 0.5** |
| Structureless area – brown | 26.3* | 10.4* | 30.6* | 27.4* | 25.6* | 29.8* | 3.1* |
| Structureless area – red | 15.4* | 10.1* | 9.8* | 49.3* | 15.5* | 12.2* | 7.1* |
| Symmetric form/pattern | 3.8** | 5.6** | 31.2** | 46.9** | 8.6** | 43.7 | 69.7** |
| Targetoid hair follicles | 35.5 | 0.5** | 6.0** | 0.0** | 4.9** | 0.2** | 0.0** |
| Ulceration | 6.8** | 22.6 | 3.9** | 3.8 | 2.8 | 0.2** | 7.8 |
| White collarette | 0.9** | 0.2** | 0.3** | 0.7** | 0.1** | 0.1** | 8.3 |
| Yellow-white globules / MAY | 2.9** | 8.1 | 3.4** | 0.0** | 0.1** | 0.0** | 0.0** |
| Zig-zag pattern / Polygons / Angulated lines / Rhomboids | 14.1** | 3.0** | 4.9 | 0.0** | 7.3 | 0.4** | 0.0** |

# 4. Usage Notes

Users of the spatial collections should distinguish unobserved characteristic cells from assessed absence. The two exhaustive-presence collections make binary decisions for their available terms but use different stored-field conventions from the spatial collections.

Original HAM10000 lesion identifiers are insufficient for a guarantee of lesion-independent partitions [22]. Dataset users should refer to the known corrected lesion-aware splitting.

Dataset users should also distinguish fixed expert opinions and validator-visible review decisions from blinded independent reference standards.

# 5. Acknowledgements

**Data Availability**
The original HAM10000 image pixels are not included and remain subject to the source dataset licence [21]. The data described in this article will be made publicly available upon publication of the final peer-reviewed version of this article. Until then, they are available from the corresponding author upon reasonable request.

**Ethics Statement**
Patient images were obtained from the previously published HAM10000 dataset [21]. No new patient photographs were acquired. Expert labelling was approved by the responsible ethics committee at the University Clinic Mannheim of Heidelberg University Medical Faculty (S-836/2024). Consent was obtained from participating experts, and the public annotation records use collection-scoped rater pseudonyms.

**Author Contributions**
S.H. and C.L.C contributed to ontology development, expert labelling, and preparation of the original draft. F.S. contributed to conceptualisation, methodology, ontology development, data curation, software, formal analysis, visualisation, project administration, and preparation of the original draft. C.N.G. contributed to conceptualisation, methodology, ontology development, and expert labelling. H.K. and B.S. contributed to ontology development, and expert labelling. M.E., E.C., F.F.G., J.L., S.S., G.P., V.M., K.D., M.S., V.G., C.S., S.W., G.F. and S.R. contributed to expert labelling. C.W. and T.H.-L contributed to formal analysis. T.C. contributed to conceptualization. M.vK. and A.K. provided supervision. T.J.B. contributed to conceptualisation, supervision, and funding acquisition. All authors approved the final manuscript.

**Conflicts of Interest Statement**
T.J.B. is the owner of Smart Health Heidelberg GmbH, a software company developing digital health applications, and has received honoraria from Novartis, Roche, Merck, and HEINE Optotechnik. K.D. and M.S. have received honoraria and travel support form BMS, MSD, Novartis, SunPharma, Regeneron, Johnson&Johnson and Pierre Fabre. The other authors declare no competing interests.

**Funding Information**
This study was funded by the Ministry of Health, Social Affairs and Integration Baden-Württemberg, Stuttgart, Germany (No. 53-5400-77/1/2) awarded to Prof. Titus J. Brinker (German Cancer Research Center, Heidelberg, Germany).